%% file: main.tex
\documentclass[10pt,twocolumn,letterpaper]{article}

\usepackage{cvpr}

\input{preamble}

\usepackage{graphicx}
\usepackage{epstopdf}
\usepackage{multirow}
\usepackage[normalem]{ulem}
\useunder{\uline}{\ul}{}
\usepackage{amsmath}
\usepackage{pifont}
\usepackage[dvipsnames]{xcolor}
\usepackage{colortbl} 
\usepackage{array}
\usepackage{rotating}
\usepackage{amssymb}
\usepackage[T1]{fontenc} 
\usepackage{calc}
\usepackage{booktabs}
\usepackage{caption} 

\newsavebox{\TumTableBox}
\newsavebox{\AteTableBox}
\newlength{\CommonTableWidth}

\definecolor{cvprblue}{rgb}{0.21,0.49,0.74}
\usepackage[pagebackref,breaklinks,colorlinks,allcolors=cvprblue]{hyperref}
\hypersetup{pdfauthor={Xin Dong, Wenhao Xu, Yiqing Huang, Shankai Chen, Zixiao Jin, Siyu Zhu, Haisheng Fu, Zhiwei Xiong, Jie Liang}}

\def\confName{CVPR}
\def\confYear{2027}

\title{SwiftEvGS: Efficient Event-Based Pose-Free Gaussian Splatting}

\author{%
Xin Dong\textsuperscript{1,2}\quad
Wenhao Xu\textsuperscript{1}\quad
Yiqing Huang\textsuperscript{2}\quad
Shankai Chen\textsuperscript{2}\quad
Zixiao Jin\textsuperscript{2}\\
Siyu Zhu\textsuperscript{2}\quad
Haisheng Fu\textsuperscript{3}\quad
Zhiwei Xiong\textsuperscript{1}\quad
Jie Liang\textsuperscript{2,*}\\
\textsuperscript{1}University of Science and Technology of China\\
\textsuperscript{2}Eastern Institute of Technology, China\quad
\textsuperscript{3}University of British Columbia
}

\makeatletter
\patchcmd{\@maketitle}{\vspace*{24pt}}{\vskip 6pt}{}{}
\patchcmd{\@maketitle}{\vskip .5em}{\vskip 0pt}{}{}
\patchcmd{\@maketitle}{\vspace*{12pt}}{\vskip -10pt}{}{}
\makeatother

\begin{document}
\raggedbottom
\twocolumn[{
  \renewcommand{\twocolumn}[1][]{#1}
  \maketitle
  \begin{center}
    \includegraphics[width=\textwidth,keepaspectratio]{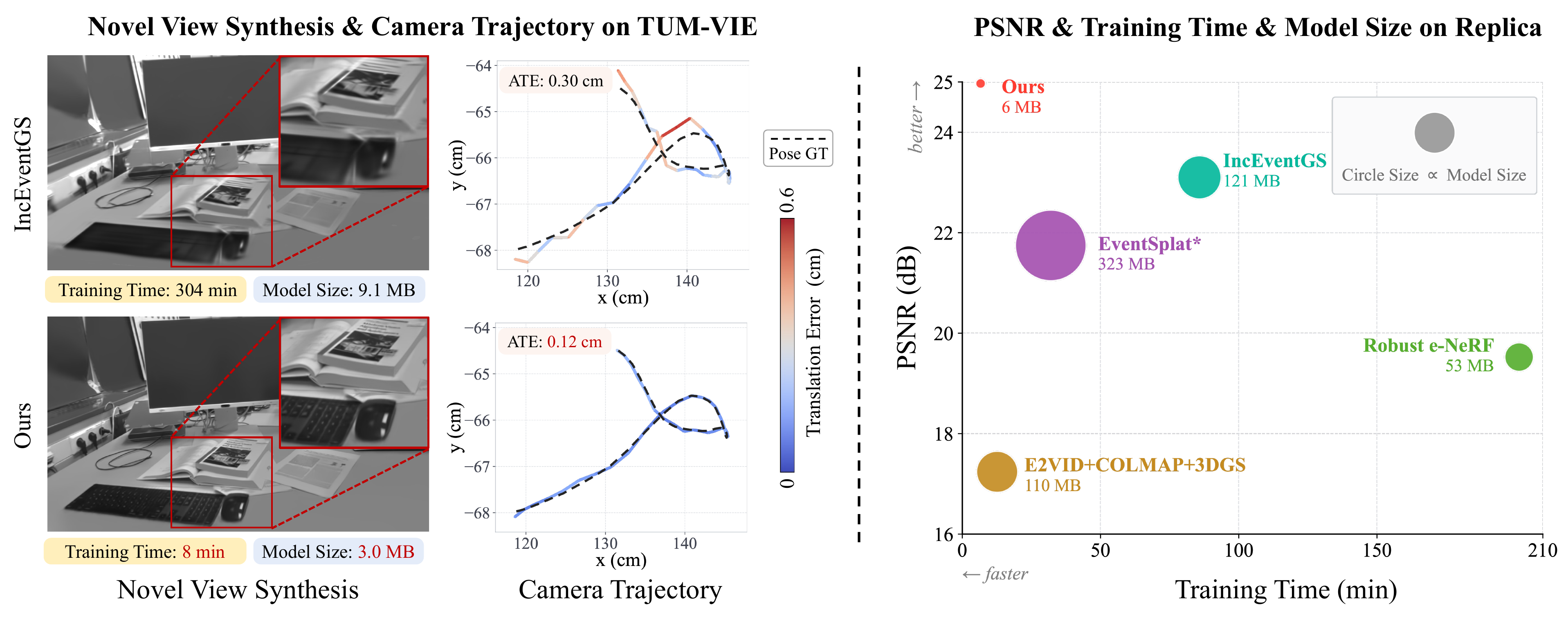}
    \captionsetup{hypcap=false}
\captionof{figure}{\textbf{Performance of SwiftEvGS and baselines.} \textbf{Left:} Novel view synthesis and camera trajectory on TUM-VIE, with training time, model size, and absolute trajectory error (ATE). \textbf{Right:} Replica PSNR versus training time, with circle indicating model size.}
  \label{fig:teaser}
  \end{center}
}]

\begingroup
\renewcommand{\thefootnote}{*}
\footnotetext{Corresponding author: Jie Liang.}
\endgroup

\begin{abstract}
Event cameras offer high temporal resolution and dynamic range for 3D Gaussian splatting (3DGS)-based novel view synthesis. Recently, pose-free event-based 3DGS methods have achieved high-fidelity reconstruction and accurate pose estimation. However, these methods rely on a time-consuming incremental reconstruction pipeline and suffer from redundant scene representations with high storage overhead. To address these issues, we propose SwiftEvGS, an efficient pose-free event-based 3DGS framework. To accelerate training, we introduce event-to-geometry initialization that bypasses incremental reconstruction. Specifically, we adapt VGGT to event data to directly predict dense 3D points and camera poses. Guided by edge cues from events, a coarse sampling then removes redundant points while preserving fine structures. To compact scene representations, we propose a multi-stage restoration and rollback pruning method. Specifically, to mitigate structure loss during pruning, we use edge information extracted from events to restore pruned Gaussians that support details. We further perform an adaptive rollback-based pruning method to determine the suitable number of Gaussians for different scenes. Experiments demonstrate state-of-the-art performance among the evaluated methods. Compared with the strongest baseline, our method reduces average training time and average model size by factors of 37 and 4, respectively, on the TUM-VIE.
\end{abstract}

\section{Introduction}
\label{sec:overview}

Reconstructing 3D scenes from images is a fundamental problem in computer vision and robotics. Recent advances in neural radiance fields (NeRF)~\cite{mildenhall2020nerf} and 3D Gaussian splatting (3DGS)~\cite{kerbl2023gaussians} have enabled high-quality scene reconstruction and photorealistic novel view synthesis. They typically learn implicit or explicit scene representations from multi-view images and camera poses. However, their performance depends heavily on the quality of the input images. Conventional frame-based cameras integrate light over an exposure interval, making their observations susceptible to motion blur during rapid camera motion and degraded image quality under low illumination. 


Event cameras offer an alternative by asynchronously recording pixel-level brightness changes. Their high temporal resolution, high dynamic range, and low latency make them well suited to fast motion and challenging lighting conditions~\cite{gallego2022survey}. Therefore, these advances have extended NeRF and 3DGS to event-based 3D reconstruction. However, most existing methods~\cite{low2023robust,klenk2023enerf,rudnev2023eventnerf,yura2024eventsplat,zahid2025e3dgs} require known camera poses, limiting their applicability when reliable pose estimates are unavailable. Recent pose-free approaches, including IncEventGS~\cite{huang2025inceventgs} and E2EGS~\cite{kim2026e2egs}, overcome this limitation by incremental reconstruction. However, the incremental tracking and mapping require time-consuming registration and optimization, while the scene representations contain redundant Gaussians that incur substantial storage costs.

To address these limitations, we propose SwiftEvGS, an efficient pose-free event-based 3DGS framework. For faster training, we introduce event-to-geometry initialization. Inspired by recent feed-forward geometry models, including DUSt3R~\cite{wang2024dust3r}, VGGT~\cite{wang2025vggt}, and $\pi^3$~\cite{wang2025pi3}, we train VGGT on event data to directly predict dense scene points and camera poses, bypassing incremental scene construction. Event cameras provide structural cues through stronger responses around contours and textured regions, while producing fewer events on flat, low-contrast surfaces. Motivated by this property, we introduce an event-guided coarse sampling strategy to remove redundant predicted points and further accelerate training while preserving fine structures. For a more compact Gaussian scene representation, we propose a multi-stage restoration and rollback pruning method. Specifically, event-guided structure restoration uses edge information extracted from events to restore pruned Gaussians that support fine details, mitigating structural loss. Rollback-based pruning combines refining optimization with quality acceptance checks to adaptively determine how many Gaussians to remove from each scene. 

As shown in~\autoref{fig:teaser}, our approach achieves state-of-the-art performance among the evaluated methods on Replica and TUM-VIE, while reducing the average training time by factors of 13 and 37 and the average model size by factors of 20 and 4, respectively, compared with IncEventGS.
Our contributions are summarized as follows:
\begin{itemize}
    \item We propose SwiftEvGS, an efficient pose-free event-based 3DGS framework for fast training, compact scenes, and high-quality reconstruction.

    \item  We introduce event-to-geometry initialization, which combines an event-based VGGT with event-guided coarse sampling, bypassing incremental reconstruction and enabling fast training.

    \item We propose multi-stage restoration and rollback pruning to obtain compact Gaussian representations by restoring structural details and adaptively determining pruning counts while controlling quality degradation.
    
    \item Experiments on datasets demonstrate state-of-the-art performance, fast training, and compact model size.
\end{itemize}


\begin{figure*}[!t]
  \centering
  \includegraphics[width=\textwidth]{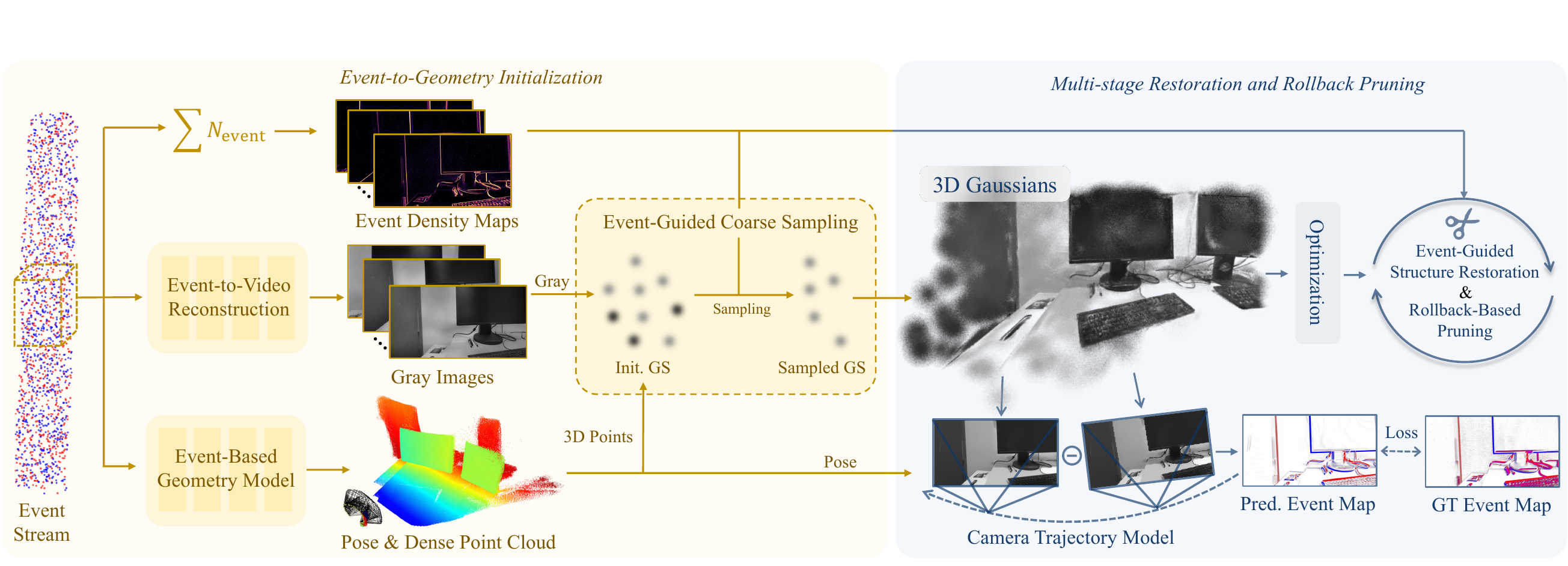}
  \caption{\textbf{Overview of SwiftEvGS.} \textbf{Left:} (1) Event-to-geometry initialization combines event-based VGGT with event-guided coarse sampling to initialize scene geometry and camera poses. And the event-to-video reconstructions provide grayscale appearance. \textbf{Right:} (2) Event-supervised scene optimization jointly optimizes the Gaussian scene and camera trajectory. (3) Multi-stage restoration and rollback pruning then compresses the scene through event-guided structure restoration and rollback-based pruning.}
  \label{fig:pipeline}
\end{figure*}

\section{Related Work}
\label{sec:related_work}

\subsection{Event-Based 3D Reconstruction}
Event-based reconstruction has extended both neural radiance fields and Gaussian splatting to asynchronous visual sensing. E-NeRF~\cite{klenk2023enerf}, Robust e-NeRF~\cite{low2023robust}, and EventNeRF~\cite{rudnev2023eventnerf} reconstruct radiance fields from events with supplied camera poses. For Gaussian representations, EventSplat~\cite{yura2024eventsplat} and Elite-EvGS~\cite{zhang2025eliteevgs} exploit event-to-video priors~\cite{rebecq2019e2vid} and structure-from-motion tools such as COLMAP~\cite{schonberger2016sfm} for initialization. EvaGaussians~\cite{yu2024evagaussians} and E2GS~\cite{deguchi2024e2gs} combine events with blurry images to recover sharp scenes; they require initial pose estimates, although EvaGaussians also refines poses during reconstruction. Ev-GS~\cite{wu2024evgs} learns Gaussian representations under event supervision, while Event3DGS~\cite{xiong2024event3dgs} targets reconstruction under rapid camera motion. EvGGS~\cite{wang2024evggs} jointly learns depth, intensity, and Gaussian prediction for cross-scene generalization. These approaches demonstrate the value of events for reconstruction but retain a dependence on externally provided or pre-estimated camera poses. IncEventGS~\cite{huang2025inceventgs} removes the need for externally supplied poses through incremental tracking and mapping, jointly optimizing camera trajectories and Gaussian scenes with pretrained depth priors~\cite{ke2024marigold} for initialization. E2EGS~\cite{kim2026e2egs} instead extracts structural edges from events to guide Gaussian initialization and reconstruction, reducing dependence on depth priors. Both follow incremental pipelines with repeated tracking and map optimization, making scene reconstruction time-consuming. Moreover, compact scene representations remain underexplored in pose-free event-based 3DGS. 


\subsection{Feed-Forward Geometry Model}
Feed-forward geometry models learn to infer scene structure from unposed images, reducing reliance on conventional multi-stage reconstruction pipelines. DUSt3R~\cite{wang2024dust3r} predicts dense point maps from image pairs, from which geometry and camera poses can be recovered. MASt3R~\cite{leroy2024mast3r} extends this formulation with dense local features to improve image matching under large viewpoint changes. VGGT~\cite{wang2025vggt}, $\pi^3$~\cite{wang2025pi3}  and Depth Anything 3~\cite{lin2025depthanything3} jointly predict camera parameters, depth, point maps, and tracks in a single forward pass. These learned geometric priors offer a new initialization route for novel view synthesis frameworks such as NeRF and 3DGS.

\subsection{3DGS Pruning}
Gaussian pruning reduces storage and rendering costs by removing redundant primitives. LightGaussian~\cite{fan2024lightgaussian} combines visibility and Gaussian attributes to estimate importance, while Lee et al.~\cite{lee2024c3dgs} learn masks based on scale and opacity. OMG~\cite{lee2025omg} incorporates local distinctiveness, and GHAP~\cite{wang2025ghap} formulates Gaussian reduction through optimal transport. Other approaches connect pruning to image formation: EAGLES~\cite{girish2024eagles} and MesonGS~\cite{xie2024mesongs} assess visible rendering contributions, whereas PUP~\cite{hanson2025pup} and Speedy-Splat~\cite{hanson2025speedysplat} use sensitivity-based importance estimates. Recently, REFINE~\cite{chen2026refine} estimates primitive importance through an analytical Hessian approximation without rendering during importance evaluation. These methods primarily target image-based reconstruction and explore different trade-offs between compactness, rendering fidelity, and pruning cost. Pruning for event-based Gaussian splatting remains underexplored.


\section{Method}
\label{sec:method}
\begin{figure*}[!t]
  \centering
  \includegraphics[width=\textwidth]{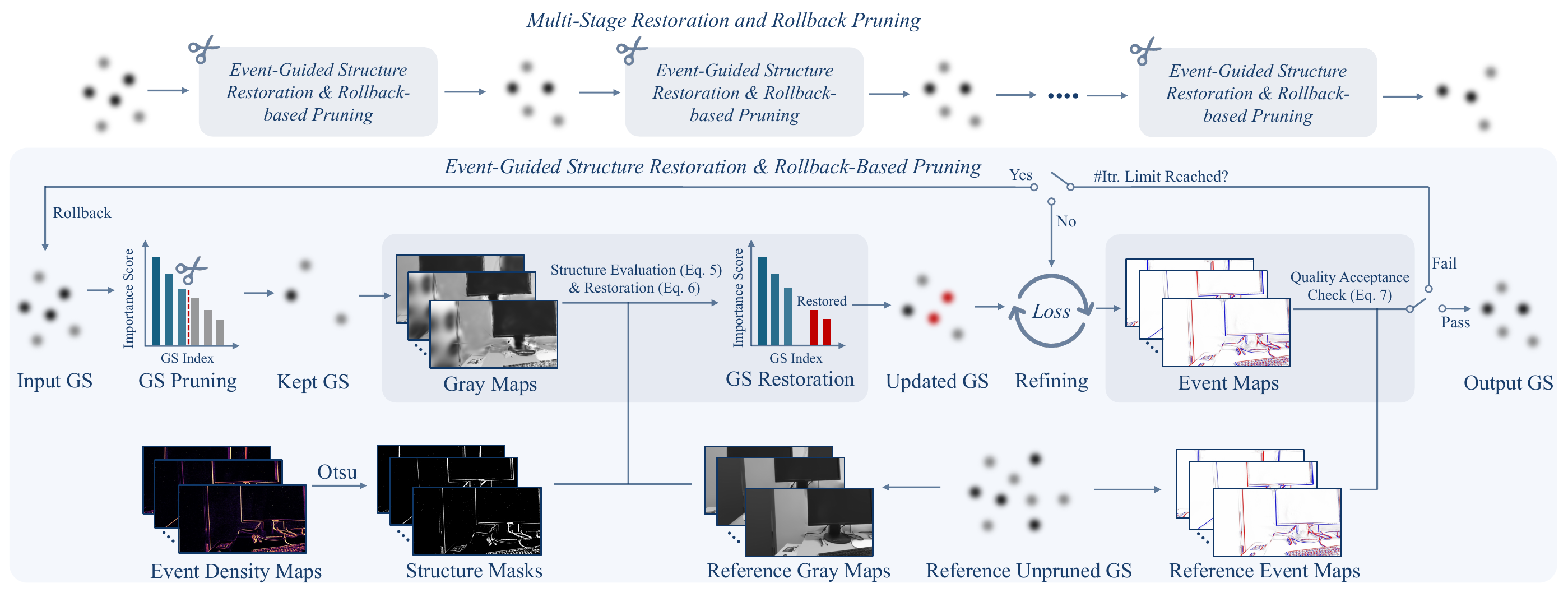}
  \caption{\textbf{Multi-stage restoration and rollback pruning.} Each stage removes low-priority Gaussians, evaluates damage in event-structure regions against a fixed unpruned reference, and restores deleted Gaussians supporting the damaged regions. Refining optimization is followed by quality checks; unsuccessful stages roll back to the preceding accepted model.}
  \label{fig:pipeline2}
\end{figure*}

Figure~\ref{fig:pipeline} illustrates SwiftEvGS, which rapidly reconstructs a compact Gaussian scene from events without externally supplied poses. Event-to-geometry initialization combines with an event-based VGGT and event-guided coarse sampling to initialize the Gaussian scene and camera poses, bypassing incremental reconstruction and accelerating training. Following joint scene and pose optimization, the multi-stage restoration and rollback pruning compresses the scene while preserving structural details through event-guided structure restoration and refinement with quality acceptance checks and rollback, as detailed in~\autoref{fig:pipeline2}.

\subsection{Event-to-Geometry Initialization}
\label{sec:geometry_init}
Given events $\mathcal{E}=\{(\mathbf{x}_k,t_k,p_k)\}$, where $\mathbf{x}_k$, $t_k$, and $p_k\in\{-1,+1\}$ denote pixel location, timestamp, and polarity. We accumulate events within each local temporal window into an event frame to align with conventional image formats, following~\cite{maqueda2018steering}. A sequence of event frames serves as input to our event-based VGGT~\cite{wang2025vggt}, fine-tuned on the event dataset TartanAir~\cite{wang2020tartanair}. The model maps $V$ frames to dense 3D point maps and camera poses:
\begin{equation}
 \{(\mathbf{P}_v^{0},\mathbf{T}_v^{0})\}_{v=1}^{V}
 =f_{\theta}\!\left(\{\mathbf{H}_v\}_{v=1}^{V}\right),
 \label{eq:event_vggt}
\end{equation}
where $\mathbf{H}_v\in\mathbb{R}^{H\times W\times 3}$ is an event frame, $\mathbf{P}_v^{0}\in\mathbb{R}^{H\times W\times 3}$ is its initial point map in a common scene coordinate system, and $\mathbf{T}_v^{0}\in\mathrm{SE}(3)$ is the corresponding initial camera pose. Here, $H$ and $W$ denote spatial resolution, and $f_{\theta}$ is the fine-tuned model.

Flattening the predicted point maps $\{\mathbf{P}_v^{0}\}$ yields the candidate point set $\mathcal{P}_{\mathrm{init}}$. Event-guided coarse sampling selects points from this set using event density to reduce training cost. Let $D_v$ denote the unsigned event density map in view $v$. Thresholding $D_v$ and removing small connected components yields an event-support mask. We divide each view into coarse cells and select
\begin{equation}
 \mathbf{p}^{*}_{v,c}=\underset{\mathbf{p}\in\mathcal{P}_{v,c}^{\mathrm{event}}}{\arg\max}
 D_v\bigl(\pi_v(\mathbf{p})\bigr),
\label{eq:event_sampling}
\end{equation}
here, $\mathcal{P}_{v,c}^{\mathrm{event}}\subseteq\mathcal{P}_{\mathrm{init}}$ contains event-supported candidates in cell $c$ outside covered regions, and $\pi_v$ projects scene points using the predicted pose $\mathbf{T}_v^{0}$ and camera intrinsics $K$. Reprojecting selected points into subsequent views with a depth-consistency check avoids redundant selection across views.

To maintain coverage of weakly textured surfaces, a second, coarser pass selects points nearest the centers of uncovered cells. We merge and deduplicate both selections into $\mathcal{P}_{\mathrm{coarse}}$, whose points initialize the means of Gaussians in $\mathcal{G}$. These points and poses initialize Gaussian geometry and the camera trajectory without incremental registration or scene expansion. Event-to-video reconstructions initialize their grayscale appearance. The initial Gaussian count follows the selected structural and background coverage, rather than a fixed point budget. 


\subsection{Event-Supervised Scene Optimization}
The predicted poses initialize the trajectory knots as $\mathbf{T}(t_v)\leftarrow\mathbf{T}_v^{0}$, where $t_v$ is the reference time of input window $v$. Following~\cite{huang2025inceventgs}, we then jointly refine $\mathcal{G}$ and $\mathbf{T}(t)$ under event supervision. Differentiable splatting produces $I(t)=\mathcal{R}(\mathcal{G},\mathbf{T}(t),K)$, where $K$ denotes camera intrinsics and poses are interpolated between temporal knots. For event window $w=[t_a,t_b]$, the observed and predicted brightness changes are
\begin{equation}
 E_w=cC_w,\qquad
 \widehat E_w=\phi(I(t_b))-\phi(I(t_a)),
\end{equation}
where $C_w$ is the signed event count, $c$ is the contrast threshold, and $\phi$ is a linear-log intensity response. We jointly optimize the Gaussian scene parameters and the camera poses at the temporal knots by minimizing the following event reconstruction loss:
\begin{equation}
\begin{split}
 \mathcal{L}_w={}&(1-\eta)\operatorname{MSE}(\widehat E_w,E_w)+\eta\mathcal{L}_{\mathrm{SSIM}}(\widehat E_w,E_w).
\end{split}
\label{eq:event_objective}
\end{equation}

\subsection{Multi-Stage Restoration and Rollback Pruning}
\label{sec:event_guided_pruning}
After sufficient optimization of the Gaussian scene, our pruning framework combines multi-stage event-guided structure restoration with rollback-based pruning to reduce model size, as illustrated in~\autoref{fig:pipeline2}. The former restores deleted Gaussians supporting damaged structures, while the latter adaptively determines the number of Gaussians to remove through multi-stage pruning, refining optimization, and acceptance checks with rollback.

Before pruning, we render grayscale images $I_v^{\mathrm{ref}}$ from the original unpruned model at fixed camera views and derive reference event maps $\widehat{E}_v^{\mathrm{ref}}$ from the corresponding image pairs. These grayscale images and event maps remain fixed throughout the entire pruning and refinement process.

At each stage, we rank the Gaussians by importance scores~\cite{hanson2025pup} and prune the lowest-scoring fraction specified by the predefined pruning rate.

\begin{table*}[!tp]
  \centering
  \caption{\textbf{NVS performance and efficiency on Replica dataset.} Time is training time in minutes, and Size is scene storage in MB. EventSplat* denotes our reproduction of EventSplat. Bold indicates the best displayed value in each scene.}
  \label{tab:replica}
  \setlength{\tabcolsep}{0.8pt}
  \renewcommand{\arraystretch}{1.18}
  \fontsize{11}{13}\selectfont
  \resizebox{\textwidth}{!}{%
  \begin{tabular}{@{}l|ccccc|ccccc|ccccc|ccccc|ccccc@{}}
  \toprule
  \multirow{2}{*}{Method} & \multicolumn{5}{c|}{room 0} & \multicolumn{5}{c|}{room 2} & \multicolumn{5}{c|}{office 0} & \multicolumn{5}{c|}{office 2} & \multicolumn{5}{c}{office 3} \\
  \cmidrule(lr){2-6}\cmidrule(lr){7-11}\cmidrule(lr){12-16}\cmidrule(lr){17-21}\cmidrule(lr){22-26}
   & {\small PSNR$\uparrow$} & {\small SSIM$\uparrow$} & {\small LPIPS$\downarrow$} & {\small Time$\downarrow$} & {\small Size$\downarrow$} & {\small PSNR$\uparrow$} & {\small SSIM$\uparrow$} & {\small LPIPS$\downarrow$} & {\small Time$\downarrow$} & {\small Size$\downarrow$} & {\small PSNR$\uparrow$} & {\small SSIM$\uparrow$} & {\small LPIPS$\downarrow$} & {\small Time$\downarrow$} & {\small Size$\downarrow$} & {\small PSNR$\uparrow$} & {\small SSIM$\uparrow$} & {\small LPIPS$\downarrow$} & {\small Time$\downarrow$} & {\small Size$\downarrow$} & {\small PSNR$\uparrow$} & {\small SSIM$\uparrow$} & {\small LPIPS$\downarrow$} & {\small Time$\downarrow$} & {\small Size$\downarrow$} \\
  \midrule
  {\normalsize E-NeRF} & 14.57 & 0.59 & 0.39 & 671 & 52 & 15.97 & 0.60 & 0.40 & 753 & 52 & 21.69 & 0.47 & 0.38 & 813 & 52 & 14.61 & 0.67 & 0.32 & 732 & 52 & 13.99 & 0.56 & 0.45 & 763 & 52 \\
  {\normalsize Robust e-NeRF} & 18.82 & 0.81 & 0.18 & 193 & 53 & 19.70 & 0.89 & 0.13 & 208 & 53 & 24.62 & 0.61 & \textbf{0.23} & 211 & 53 & 14.73 & 0.79 & 0.23 & 192 & 53 & 19.75 & 0.85 & 0.15 & 203 & 53 \\
  {\normalsize E2VID+COLMAP} & 16.35 & 0.82 & 0.22 & 14 & 124 & 19.05 & 0.80 & 0.27 & 13 & 130 & 20.88 & 0.51 & 0.34 & 13 & 128 & 14.08 & 0.80 & 0.29 & 12 & 92 & 15.84 & 0.78 & 0.27 & 11 & 75 \\
  {\normalsize E2VID+VGGT} & 16.29 & 0.81 & 0.24 & 16 & 234 & 19.17 & 0.82 & 0.25 & 15 & 217 & 20.87 & 0.51 & 0.34 & 12 & 180 & 14.07 & 0.79 & 0.29 & 13 & 140 & 15.82 & 0.78 & 0.26 & 12 & 111 \\
  {\normalsize EventSplat*} & 20.51 & 0.85 & 0.15 & 34 & 246 & 21.08 & 0.85 & 0.13 & 29 & 235 & 24.56 & 0.58 & 0.25 & 34 & 587 & 23.54 & 0.88 & \textbf{0.16} & 32 & 279 & 19.04 & 0.89 & 0.13 & 31 & 270 \\
  {\normalsize IncEventGS} & 23.74 & 0.85 & 0.18 & 84 & 108 & 24.85 & 0.80 & 0.22 & 84 & 117 & 24.85 & 0.49 & 0.32 & 83 & 127 & 21.93 & 0.80 & 0.25 & 84 & 115 & 20.14 & 0.88 & 0.15 & 94 & 139 \\
  {\normalsize Ours} & \textbf{24.24} & \textbf{0.89} & \textbf{0.14} & \textbf{7} & \textbf{8} & \textbf{25.70} & \textbf{0.91} & \textbf{0.11} & \textbf{6} & \textbf{4} & \textbf{25.55} & \textbf{0.62} & \textbf{0.23} & \textbf{6} & \textbf{6} & \textbf{25.66} & \textbf{0.89} & \textbf{0.16} & \textbf{7} & \textbf{8} & \textbf{23.69} & \textbf{0.91} & \textbf{0.12} & \textbf{6} & \textbf{4} \\
  \bottomrule
  \end{tabular}%
  }
  \end{table*}

\begin{table*}[!tp]
  \centering
  \caption{\textbf{NVS performance and efficiency on TUM-VIE dataset.} Time is training time in minutes, and Size is scene storage in MB. EventSplat* denotes our reproduction of EventSplat. Bold indicates the best displayed value in each scene.}
  \label{tab:tumvie_quality}
  \setlength{\tabcolsep}{0.8pt}
  \renewcommand{\arraystretch}{1.18}
  \fontsize{11}{13}\selectfont
  \resizebox{\textwidth}{!}{%
  \begin{tabular}{@{}l|ccccc|ccccc|ccccc|ccccc|ccccc@{}}
  \toprule
  \multirow{2}{*}{Method} & \multicolumn{5}{c|}{desk} & \multicolumn{5}{c|}{desk 2} & \multicolumn{5}{c|}{1d-trans} & \multicolumn{5}{c|}{3d-trans} & \multicolumn{5}{c}{6dof} \\
  \cmidrule(lr){2-6}\cmidrule(lr){7-11}\cmidrule(lr){12-16}\cmidrule(lr){17-21}\cmidrule(lr){22-26}
   & {\small PSNR$\uparrow$} & {\small SSIM$\uparrow$} & {\small LPIPS$\downarrow$} & {\small Time$\downarrow$} & {\small Size$\downarrow$} & {\small PSNR$\uparrow$} & {\small SSIM$\uparrow$} & {\small LPIPS$\downarrow$} & {\small Time$\downarrow$} & {\small Size$\downarrow$} & {\small PSNR$\uparrow$} & {\small SSIM$\uparrow$} & {\small LPIPS$\downarrow$} & {\small Time$\downarrow$} & {\small Size$\downarrow$} & {\small PSNR$\uparrow$} & {\small SSIM$\uparrow$} & {\small LPIPS$\downarrow$} & {\small Time$\downarrow$} & {\small Size$\downarrow$} & {\small PSNR$\uparrow$} & {\small SSIM$\uparrow$} & {\small LPIPS$\downarrow$} & {\small Time$\downarrow$} & {\small Size$\downarrow$} \\
  \midrule
  {\normalsize E-NeRF} & 11.59 & 0.48 & 0.60 & 612 & 51 & 11.06 & 0.43 & 0.60 & 611 & 51 & 10.50 & 0.46 & 0.66 & 546 & 51 & 11.48 & 0.40 & 0.58 & 493 & 51 & 11.37 & 0.37 & 0.56 & 529 & 51 \\
  {\normalsize Robust e-NeRF} & 14.23 & 0.75 & 0.36 & 236 & 53 & 14.02 & 0.70 & 0.33 & 234 & 53 & 15.50 & 0.63 & 0.38 & 253 & 53 & 14.89 & 0.67 & 0.37 & 264 & 53 & 12.86 & 0.47 & 0.51 & 255 & 53 \\
  {\normalsize E2VID+COLMAP} & 10.62 & 0.57 & 0.55 & 20 & 60 & 10.18 & 0.49 & 0.60 & 22 & 123 & 11.50 & 0.56 & 0.51 & 22 & 57 & 11.47 & 0.58 & 0.47 & 20 & 52 & 10.62 & 0.48 & 0.79 & 22 & 77 \\
  {\normalsize E2VID+VGGT} & 10.35 & 0.55 & 0.62 & 20 & 92 & 10.38 & 0.50 & 0.57 & 21 & 152 & 10.43 & 0.50 & 0.82 & 18 & 82 & 11.06 & 0.57 & 0.54 & 19 & 91 & 10.76 & 0.49 & 0.71 & 21 & 84 \\
  {\normalsize EventSplat*} & 14.38 & 0.74 & 0.34 & 83 & 48 & 9.74 & 0.48 & 0.63 & 88 & 65 & 13.87 & 0.70 & 0.37 & 82 & 35 & 12.59 & 0.65 & 0.33 & 85 & 41 & 10.96 & 0.50 & 0.76 & 92 & 38 \\
  {\normalsize IncEventGS} & 15.83 & 0.75 & 0.30 & 305 & 5 & 10.97 & 0.60 & 0.39 & 304 & 9 & 15.26 & 0.72 & 0.24 & 292 & 6 & 11.98 & 0.67 & 0.35 & 301 & 9 & \textbf{14.42} & 0.56 & 0.43 & 341 & 13 \\
  {\normalsize Ours} & \textbf{16.86} & \textbf{0.84} & \textbf{0.22} & \textbf{8} & \textbf{1} & \textbf{14.56} & \textbf{0.78} & \textbf{0.25} & \textbf{8} & \textbf{3} & \textbf{16.50} & \textbf{0.75} & \textbf{0.21} & \textbf{8} & \textbf{1} & \textbf{15.74} & \textbf{0.73} & \textbf{0.26} & \textbf{8} & \textbf{2} & 14.12 & \textbf{0.59} & \textbf{0.35} & \textbf{9} & \textbf{3} \\
  \bottomrule
  \end{tabular}%
  }
  \end{table*}

\subsubsection{Event-Guided Structure Restoration}
\label{sec:event_importance}
Pruning may result in structural loss. To evaluate the structure damage, we first obtain a structure mask $M_v$ by applying Otsu thresholding~\cite{otsu1979threshold} to its event density map for each reference view $v$. We compare the rendering $I_v$ from pruned model with the reference $I_v^{\mathrm{ref}}$ and compute the normalized structure error as
\begin{equation}
 e_v(\mathbf{u})=M_v(\mathbf{u})
 \frac{(I_v(\mathbf{u})-I_v^{\mathrm{ref}}(\mathbf{u}))^2}
 {\operatorname{Var}_{M_v}(I_v^{\mathrm{ref}})+\epsilon}.
\label{eq:structural_error}
\end{equation}
Then, we mitigate structure errors through event-guided structure restoration. We get a restoration score for each deleted Gaussian primitive as follows:
\begin{equation}
 R_i=\sum_{v,\mathbf{u}}T_{iv}(\mathbf{u})\alpha_{iv}(\mathbf{u})e_v(\mathbf{u}),
\label{eq:render_importance}
\end{equation}
where $T_{iv}$ is the transmittance and $\alpha_{iv}$ is the opacity of Gaussian $i$ at the pixel. We restore candidate Gaussians to the pruned model in batches, following the descending order of their restoration scores. After each restoration, we re-render the model and recompute the structure error using Eq.~\ref{eq:structural_error}. We obtain the mean structure error $\bar{e}$ by averaging $e_v$ over pixels within each structure mask $M_v$ and then across views. Restoration stops when $\bar{e}<\tau$. An analysis of $\tau$ is provided in Figure~\ref{fig:pruning_ablation} (a).

\subsubsection{Rollback-Based Pruning}
\label{sec:contribution_pruning}
\label{sec:progressive_pruning}
After pruning and structure restoration, we refine the remaining Gaussians under event supervision and use an acceptance threshold to evaluate the refined model. For each fixed view pair $v\in\mathcal{V}$, let $\mathcal{J}_v$ denote the loss $\mathcal{L}_w$ in Eq.~\ref{eq:event_objective} evaluated over its corresponding event window $w$. We render the refined model to obtain $\widehat{E}_v(\mathcal{G})$ and compute $\mathcal{J}_v(\mathcal{G})$. The reference loss $\mathcal{J}_v^{\mathrm{ref}}$ uses the fixed reference event map $\widehat{E}_v^{\mathrm{ref}}$, with both losses evaluated against the same observed events. The mean relative loss increase is
\begin{equation}
 \Delta(\mathcal{G})=\frac{1}{|\mathcal{V}|}\sum_{v\in\mathcal{V}}
 \left(\frac{\mathcal{J}_v(\mathcal{G})}{\mathcal{J}_v^{\mathrm{ref}}}-1\right).
\label{eq:relative_loss}
\end{equation}
The refined model passes the event-loss acceptance criterion when $\Delta(\mathcal{G})<\delta_{\mathrm{acc}}$, where $\delta_{\mathrm{acc}}$ bounds the allowable loss increase relative to the fixed unpruned reference. Refinement stops once the acceptance criterion is satisfied, and the refined model proceeds to the next stage for finer-grained pruning. If the refinement iteration limit is reached without acceptance, we treat the current pruning as overly aggressive, perform a rollback to the input model from this stage, and proceed to the next stage with a lower pruning rate. By retaining accepted pruning results and rolling back unsuccessful attempts, our multi-stage restoration and rollback pruning adaptively determines how many Gaussian primitives to remove while controlling quality degradation.


\section{Experimental Results}
\label{sec:results}

\begin{figure*}[!t]
  \centering
  \includegraphics[width=\textwidth,height=\textheight,keepaspectratio]{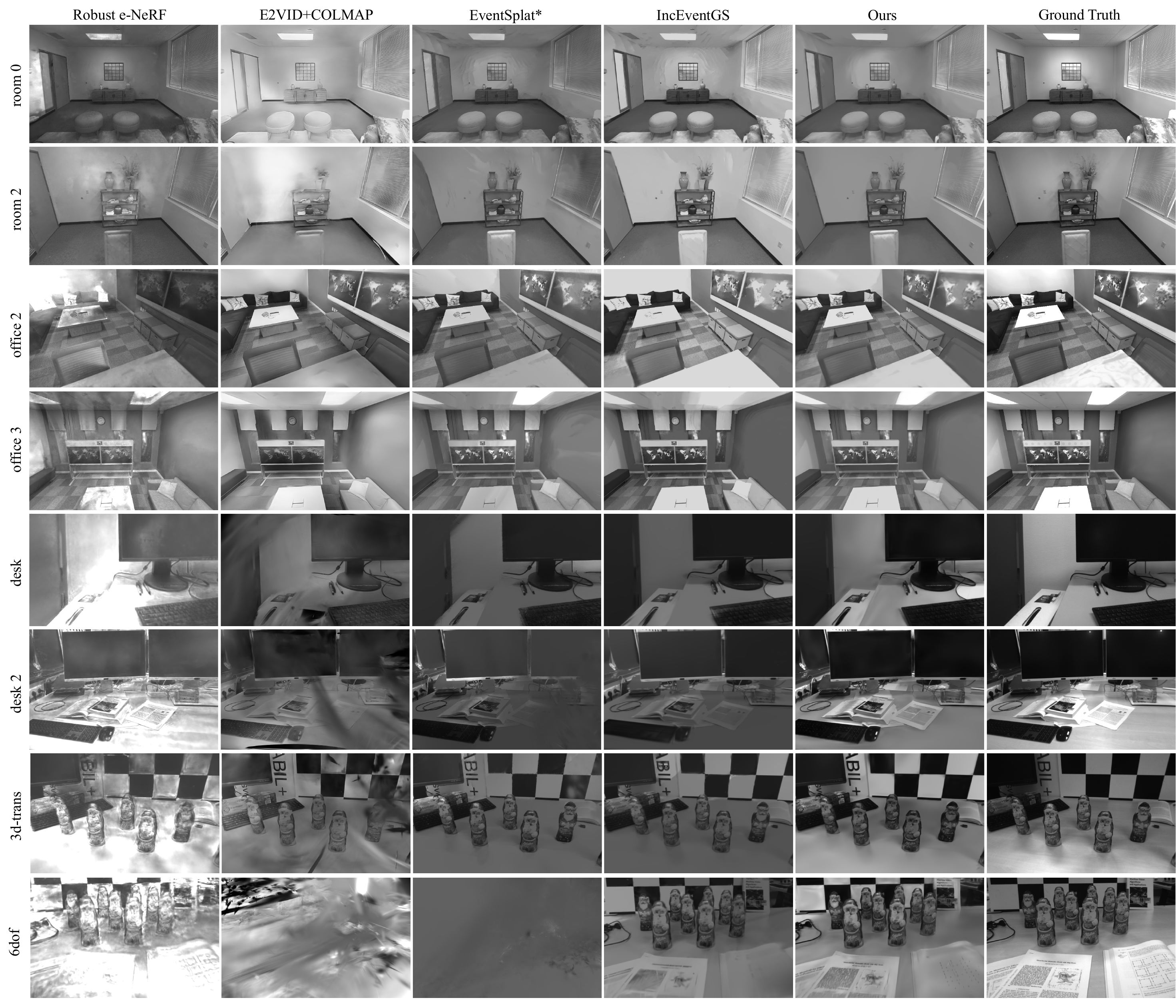}
  \caption{\textbf{Novel view synthesis on Replica and TUM-VIE datasets.} Rows show room 0, room 2, office 2, office 3, desk, desk 2, 3d-trans and 6dof. Columns show Robust e-NeRF, E2VID+COLMAP, EventSplat*, IncEventGS, ours and reference images.}
  \label{fig:replica_view}
\end{figure*}

\subsection{Experiment Settings}
\label{sec:experimental_setup}

\noindent\textbf{Implementation details.}\enspace
We represent each local event window as an event frame following~\cite{maqueda2018steering} and use VGGT fine-tuned on event data from the synthetic dataset TartanAir~\cite{wang2020tartanair} to predict initial camera poses and dense point maps. Specifically, we fine-tune the DINOv2 backbone of VGGT~\cite{wang2025vggt} using LoRA with a rank of $r=32$. E2VID~\cite{rebecq2019e2vid} provides grayscale appearance initialization. Event-guided coarse sampling determines the initial Gaussian set, after which we jointly optimize the scene and camera trajectory under event supervision for 4000 iterations. After optimization, we perform multi-stage restoration and rollback pruning to compress the Gaussian representation, using importance scores from~\cite{hanson2025pup}, followed by event-guided structure restoration and refining with acceptance checks and rollback. We use four pruning stages with different pruning rates of 80\%, 60\%, 40\%, and 20\%, and corresponding refining iteration limits of 2,000, 1,500, 1,000, and 500. During refinement, we check whether the quality acceptance criterion is satisfied every 100 iterations. We set the structure restoration threshold to $\tau=0.05$ and the acceptance threshold to $\delta_{\mathrm{acc}}=0.02$ (2\%), based on the analyses in Figure~\ref{fig:pruning_ablation} (a) and (b), respectively. All experiments are conducted on a single NVIDIA A100 GPU with 40 GB of memory.

\noindent\textbf{Baseline methods.}\enspace
We compare against the event-based radiance-field methods E-NeRF~\cite{klenk2023enerf} and Robust e-NeRF~\cite{low2023robust}, and the Gaussian-based methods EventSplat~\cite{yura2024eventsplat} and IncEventGS~\cite{huang2025inceventgs}. EventSplat* denotes our reproduction. We additionally evaluate E2VID+COLMAP and E2VID+VGGT, which reconstruct intensity images with E2VID, estimate initial poses and geometry using COLMAP~\cite{schonberger2016sfm} or VGGT~\cite{wang2025vggt}, and optimize 3DGS~\cite{kerbl2023gaussians} scenes with image supervision. The trajectory comparison also includes DEVO~\cite{klenk2024devo}.

\noindent\textbf{Datasets and evaluation.}\enspace
We evaluate on five Replica~\cite{straub2019replica, huang2025inceventgs} scenes (room 0, room 2, office 0, office 2, and office 3) and five TUM-VIE~\cite{klenk2021tumvie} sequences (desk, desk 2, 1d-trans, 3d-trans, and 6dof). We report PSNR, SSIM, and LPIPS for novel view synthesis (NVS) quality, training time in minutes, and model size in MB. For NVS, we render images from the frame camera viewpoints and evaluate them against the corresponding captured frames, which serve as ground-truth references. We evaluate camera accuracy using the evo toolkit~\cite{grupp2017evo} and report absolute trajectory error (ATE) as translation RMSE in centimeters after Sim(3) alignment.


\begin{table*}[!t]
\centering
\caption{
\textbf{Camera trajectory accuracy on the Replica and TUM-VIE datasets.}
We report absolute trajectory error (ATE) as translation RMSE in centimeters.
Lower is better, and the best result for each scene is shown in bold.
}
\label{tab:ate}

\setlength{\tabcolsep}{5pt}
\renewcommand{\arraystretch}{1.12}
\scriptsize

\begin{tabular}{@{}l|ccccc|ccccc@{}}
    \toprule
    \multirow{2}{*}{Method}
    & \multicolumn{5}{c|}{Replica}
    & \multicolumn{5}{c@{}}{TUM-VIE} \\

    \cmidrule(lr){2-6}
    \cmidrule(lr){7-11}

    & room 0 & room 2 & office 0 & office 2 & office 3
    & desk & desk 2 & 1d-trans & 3d-trans & 6dof \\

    \midrule

    DEVO & 0.5241 & 0.5401 & 0.5921 & 0.4266 & 0.6759 & 0.6470 & 0.4129 & 0.9021 & 2.2174 & 0.2596 \\
    E2VID+COLMAP & 0.2199 & 2.1968 & 1.0321 & 0.3179 & 0.6643 & 0.7791 & 1.1800 & 0.1501 & 0.3947 & 1.4750 \\
    E2VID+VGGT & 0.6236 & 1.1803 & 0.5616 & 0.7238 & 0.8406 & 0.9726 & 0.4777 & 0.1444 & 0.3419 & 0.9853 \\
    IncEventGS & 0.2419 & 0.1715 & 0.3447 & 0.1686 & 0.1629 & 0.2841 & 0.3037 & 0.1512 & 0.1795 & 0.2796 \\
    Ours & \textbf{0.1261} & \textbf{0.1135} & \textbf{0.2011} & \textbf{0.1567} & \textbf{0.1508} & \textbf{0.0585} & \textbf{0.1202} & \textbf{0.1080} & \textbf{0.1550} & \textbf{0.1872} \\

    \bottomrule
\end{tabular}%
\end{table*}

\begin{figure*}[!t]
  \centering
  \includegraphics[width=\textwidth]{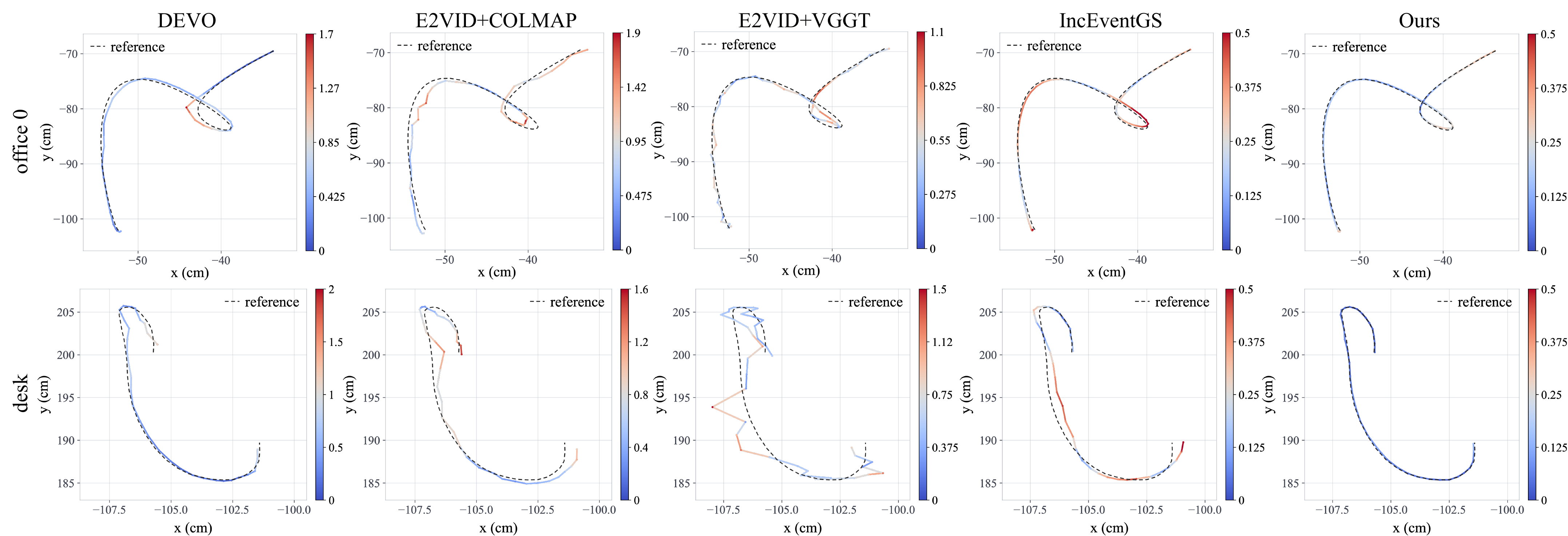}
  \caption{\textbf{Camera trajectories on Replica office 0 and TUM-VIE desk.} The top and bottom rows show office 0 and desk, respectively. Columns compare DEVO, E2VID+COLMAP, E2VID+VGGT, IncEventGS, and ours. Dashed black curves indicate reference trajectories and estimated trajectories are colored by translation error in centimeters. IncEventGS and ours share the same color scale for direct comparison, while the other methods use separate scales as indicated by their color bars.}
  \label{fig:tum_pose}
\end{figure*}

\subsection{Novel View Synthesis}
\label{sec:nvs_results}



\noindent\textbf{Quantitative comparison.}\enspace As shown in Tables~\ref{tab:replica} and~\ref{tab:tumvie_quality}, our method achieves state-of-the-art NVS performance on both synthetic and real-world datasets, while producing more compact scene representations and achieving the fastest reported training times among the evaluated methods. Compared with existing event-based reconstruction methods, it offers a favorable balance between rendering quality, training efficiency, and model size. These results indicate that reducing Gaussian redundancy can yield compact scene representations while preserving NVS fidelity.

\noindent\textbf{Qualitative comparison.}\enspace As shown in~Figure~\ref{fig:replica_view}, the qualitative comparisons on Replica and TUM-VIE show that our method produces sharper details and fewer visible artifacts than the compared methods. On Replica, it preserves well-defined structures, whereas several baselines exhibit blurred textures and artifacts. On TUM-VIE, our reconstructions retain distinct, better contours and fine patterns despite the challenges of real-world event observations. These comparisons suggest that our compact representations preserve both overall scene structure and local details. The visual results are consistent with the quantitative findings and further support the effectiveness of our approach.

\subsection{Camera Trajectory}
\label{sec:pose_results}

Our method achieves the lowest ATE across the evaluated Replica scenes and TUM-VIE sequences as shown in Table~\ref{tab:ate}. Compared with IncEventGS, it yields lower trajectory errors on both datasets, indicating more accurate camera motion estimates. Figure~\ref{fig:tum_pose} shows that our estimated paths closely follow the reference trajectories.

\subsection{Ablation Study}
\label{sec:ablation}
\subsubsection{Event-to-Geometry Initialization}


\begin{table}[!t]
  \centering
  \setlength{\tabcolsep}{3pt}
  \renewcommand{\arraystretch}{1.18}
  \scriptsize
  \resizebox{\columnwidth}{!}{%
  \begin{tabular}{@{}c|lcccccc@{}}
    \toprule
    \textbf{Stage} & \textbf{Method}
    & \textbf{PSNR}$\uparrow$ & \textbf{SSIM}$\uparrow$
    & \textbf{LPIPS}$\downarrow$
    & \textbf{ATE}$\downarrow$
    & \shortstack{\textbf{Time}$\downarrow$}
    & \shortstack{\textbf{Size}$\downarrow$} \\
    \midrule
    \multirow{3}{*}{\shortstack{Initialization}}
    & E2VID+COLMAP &12.12 &0.67 &0.33 & 0.41 & 10 & 2 \\
    & E2VID+VGGT & 13.83 & 0.68 &0.32 & 0.29 &8 & 2 \\
    & \textbf{event-based VGGT (Ours)} & \textbf{15.56} & \textbf{0.74} & \textbf{0.26} & \textbf{0.13} & \textbf{8} & \textbf{2} \\
    \midrule
    \multirow{3}{*}{Sampling}
    & w/o Sampling & 13.82 & 0.70 & 0.29 & 0.13 & 38 & 97 \\
    & Uniform Sampling&14.42 & 0.72 &0.28 & 0.13 & 8 & 2 \\
    & \textbf{event-guided coarse sampling (Ours)} & \textbf{15.56} & \textbf{0.74} & \textbf{0.26} & \textbf{0.13} & \textbf{8} & \textbf{2} \\

    \bottomrule
  \end{tabular}%
  }
  \caption{\textbf{Ablation results for geometry initialization and sampling on TUM-VIE.} We compare E2VID+COLMAP, E2VID+VGGT, and event-based VGGT for geometry initialization, and use all predicted points, uniform sampling, and event-guided coarse sampling for Gaussian initialization. PSNR is in dB, ATE in cm, Time in minutes, and Size in MB. Time and Size are rounded to integers.}
  \label{tab:abl_stages}
\end{table}

\begin{figure}[!t]
  \centering
  \includegraphics[width=\columnwidth]{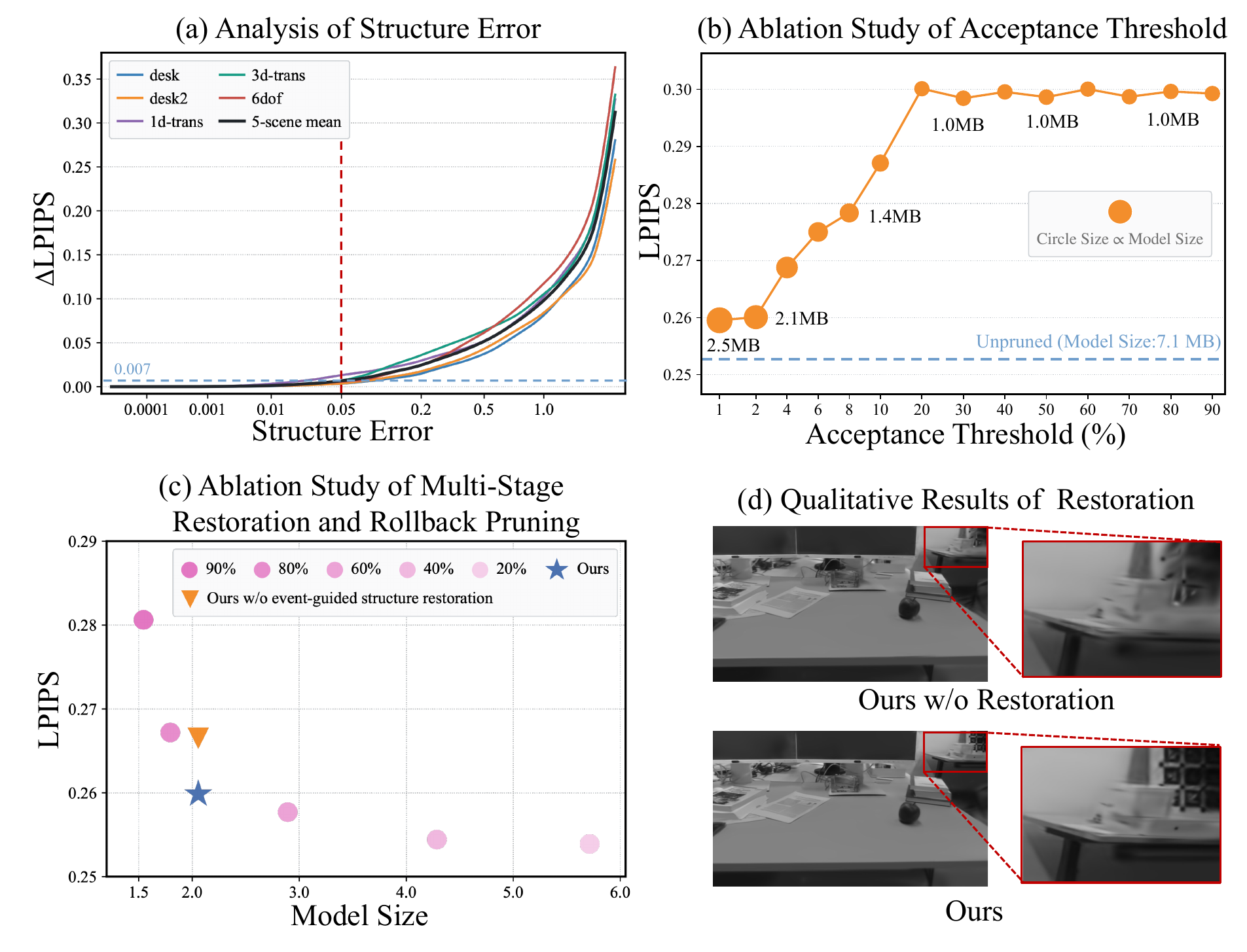}
  \caption{\textbf{Ablation study of pruning stage on TUM-VIE.} (a) $\Delta$LPIPS relative to the unpruned model versus mean structure error, used to select the structure restoration threshold $\tau$. (b) LPIPS versus the acceptance threshold $\delta_{\mathrm{acc}}$. (c) Model size and LPIPS for the pruning variants. The labels 90\%, 80\%, 60\%, 40\%, and 20\% denote the initial Gaussian deletion ratios in single-stage pruning. Event-guided structure restoration subsequently restores some deleted Gaussians, so the final model size deviates from that implied by the input pruning ratio. (d) Rendered details with and without event-guided structure restoration.}
  \label{fig:pruning_ablation}
\end{figure}

\noindent\textbf{Event-Based VGGT.}\enspace
To evaluate the effectiveness of our trained VGGT, we replace the event-based VGGT with E2VID+COLMAP and E2VID+vanilla VGGT, respectively. As shown in Table~\ref{tab:abl_stages}, event-based VGGT achieves better reconstruction quality and lower trajectory error while maintaining a similarly compact final model and short training time. These results support the benefit of adapting geometric prediction to event data.

\noindent\textbf{Event-Guided Coarse Sampling.}\enspace
To evaluate our event-guided coarse sampling strategy, we compare it with two alternatives that either use all points predicted by VGGT for Gaussian initialization without sampling or uniformly sample the same number of points as our method. As shown in Table~\ref{tab:abl_stages}, our strategy achieves faster training and better reconstruction quality than using all predicted points. It also outperforms uniform sampling under the same initial point budget, demonstrating the effectiveness of event-guided coarse sampling for accurate reconstruction.

\subsubsection{Multi-Stage Restoration and Rollback Pruning}
\noindent\textbf{Structure restoration threshold.}\enspace
We use LPIPS to assess perceptual degradation, as it captures changes in visual structures and textures. We progressively remove Gaussians from structural regions and examine the relationship between the mean structure error $\bar{e}$ and the LPIPS increase $\Delta$LPIPS, both measured relative to the unpruned model, as shown in Figure~\ref{fig:pruning_ablation}(a). When $\bar{e}\leq 0.05$, $\Delta$LPIPS remains small, indicating limited perceptual degradation. We therefore set $\tau=0.05$ as the stopping threshold for structure restoration.

\noindent\textbf{Acceptance threshold.}\enspace
The ablation of the acceptance threshold $\delta_{\mathrm{acc}}$ in Figure~\ref{fig:pruning_ablation} (b) illustrates the trade-off between model compactness and reconstruction quality. We set $\delta_{\mathrm{acc}}=0.02$(2\%) to balance these objectives, as looser thresholds yield smaller models at the cost of greater perceptual error.

\begin{samepage}
\noindent\textbf{Event-Guided Structure Restoration.}\enspace
We compare pruning with and without event-guided structure restoration under the same model size. As shown in Figure~\ref{fig:pruning_ablation} (c) and (d), our restoration strategy improves reconstruction quality and better preserves fine structures.
\par
\end{samepage}

\noindent\textbf{Rollback-Based Pruning.}\enspace
We compare our rollback-based pruning strategy with single-stage pruning at different fixed pruning ratios in Figure~\ref{fig:pruning_ablation} (c). Each fixed-rate baseline performs a single pruning stage, followed by event-guided structure restoration and refinement. Since restoration reinstates some deleted Gaussians, the final model size differs from that implied by the nominal pruning ratio. Our method achieves a favorable balance between model size and image quality by adaptively controlling pruning across multiple stages, limiting both quality degradation and scene redundancy.

\begin{figure}[!t]
  \centering
  \includegraphics[width=0.94\columnwidth]{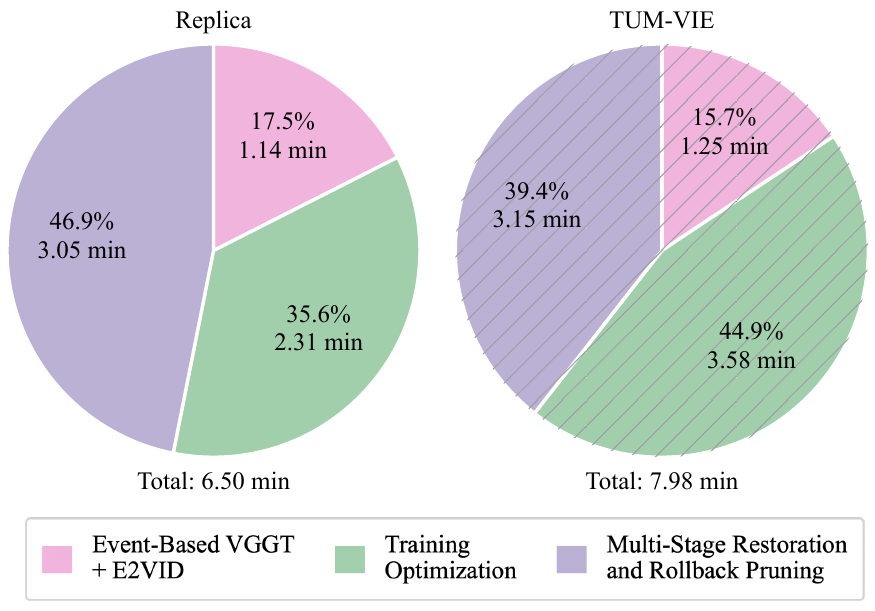}
  \caption{\textbf{Runtime breakdown on Replica and TUM-VIE.} Mean per-scene times for initialization, optimization, and pruning, with total training times below.}
  \label{fig:time_breakdown}
\end{figure}

\subsubsection{Runtime Breakdown}
\label{sec:runtime_breakdown}
Figure~\ref{fig:time_breakdown} summarizes the total runtime and runtime of each stage on Replica and TUM-VIE. Please refer to the supplementary material for further experiments and analyses.

\section{Conclusion}
\label{sec:conclusion}
We presented SwiftEvGS for efficient pose-free Gaussian reconstruction from event streams. Event-to-geometry initialization combines event-based VGGT with event-guided coarse sampling to initialize the scene without incremental reconstruction. The multi-stage restoration and rollback pruning then compresses the representation through event-guided structure restoration and rollback-based pruning, adaptively reducing the number of Gaussians for different scenes while preserving structural details and controlling quality degradation. Experiments on Replica and TUM-VIE demonstrate high-quality reconstruction and accurate camera trajectories, together with fast training and compact models.




{
    \small
    \bibliographystyle{ieeenat_fullname}
    \bibliography{ref}
}


\end{document}

%% file: preamble.tex
\usepackage{currfile} 

\usepackage{caption} 

